\documentclass[10pt,conference]{IEEEtran}
\usepackage{algorithmic}
\usepackage{amsmath,amssymb,amsfonts}
\usepackage{array}
\usepackage{balance}
\usepackage{booktabs}
\usepackage{cite}
\usepackage{colortbl}
\usepackage{enumitem}
\usepackage{graphicx}
\usepackage{listings}
\usepackage{multirow}
\usepackage{textcomp}
\usepackage{xcolor}
\usepackage{xurl}
\definecolor{postscoreblue}{RGB}{222,235,247}

\lstdefinestyle{pmstyle}{
  basicstyle=\scriptsize\ttfamily,
  breaklines=true,
  breakindent=0pt,
  columns=fullflexible,
  keepspaces=true,
  showstringspaces=false,
  frame=single,
  framesep=4pt,
  xleftmargin=3pt,
  xrightmargin=3pt,
  aboveskip=2pt,
  belowskip=2pt,
}

\newcommand{\observation}[1]{%
  \par\vspace{0.4em}\noindent\fbox{\parbox{0.96\columnwidth}{\small #1}}\par\vspace{0.4em}%
}
\def\BibTeX{{\rm B\kern-.05em{\sc i\kern-.025em b}\kern-.08em
    T\kern-.1667em\lower.7ex\hbox{E}\kern-.125emX}}

\newcommand\lp[1]{}
\newcommand\hy[1]{}
\newcommand\mh[1]{}

\usepackage[hidelinks]{hyperref}
\usepackage{xurl}
\newcommand{\doilink}[1]{doi:~\href{https://doi.org/#1}{#1}}
\begin{document}
\bstctlcite{IEEEexample:BSTcontrol}

\title{PostScore: Measuring Incident Postmortem Quality and Its Relationship to Future Incident Rates}

\author{\IEEEauthorblockN{Luan Pham\IEEEauthorrefmark{1},
Minghua Ma\IEEEauthorrefmark{2},
Chetan Bansal\IEEEauthorrefmark{2},
Saravan Rajmohan\IEEEauthorrefmark{2},\\
Yingnong Dang\IEEEauthorrefmark{2},
Dongmei Zhang\IEEEauthorrefmark{2},
Hongyu Zhang\IEEEauthorrefmark{3}}
\IEEEauthorblockA{\IEEEauthorrefmark{1}RMIT University, Melbourne, Australia, luan.pham@rmit.edu.au}
\IEEEauthorblockA{\IEEEauthorrefmark{2}Microsoft, Redmond, WA, USA, \{minghuama, chetanb, saravan.rajmohan, Dang.Yingnong, dongmeiz\}@microsoft.com}
\IEEEauthorblockA{\IEEEauthorrefmark{3}Chongqing University, Chongqing, China, hyzhang@cqu.edu.cn}}

\maketitle
\pagestyle{plain}

\begin{abstract}
Postmortems are the artifacts through which teams learn from failures, yet no framework exists for assessing their quality. On a decade of incident records at Microsoft, we find that the learning content migrates across postmortem fields, and a completed field merely indicates that text was entered, not that the analysis is sound, so any proxy keyed to fields tracks authoring convention rather than analysis quality. We propose \textbf{PostScore}, a quality assessment framework for incident postmortem data. PostScore applies a thirteen-dimension anchored rubric under the FACT pillars (Facts, Analysis, Clarity, Transfer), scoring each dimension in an independent judge call under a three-valued sufficiency gate, and reduces the per-dimension scores to a quality composite. Across three LLM judge families, the PostScore composite is stable (Pearson $r \geq 0.85$) and 7 of 13 dimensions reach good agreement. PostScore cites evidence consistent with a human-curated dataset and resists the order and length biases that affect LLM judges. Within the same team, a one-step rise in the PostScore composite at quarter $q$ is associated with a 34\% lower incident rate at quarter $q+1$, while proxies return null estimates on the same data. Finally, on 300 public postmortems from 60 organizations, PostScore detects inconsistencies such as conflicting durations or root causes.
\end{abstract}


\section{Introduction}
\label{sec:intro}

Cloud systems fail, which may lead to severe economic losses~\cite{yahoo_amazon_downtime_2018, pham2026eventadl} or even fatalities~\cite{Gregory2025Optus}. After an incident is resolved, the team writes a \emph{postmortem}, a semi-structured record of what went wrong. A typical postmortem documents the outage timeline, the root cause, the mitigation steps, and the action items meant to prevent recurrence. Figure~\ref{fig:postmortem-example} shows an example from our dataset. We study these \emph{incident postmortems}, not project retrospectives~\cite{birk2002postmortem, dingsoyr2005postmortem} or game-development postmortems~\cite{washburn2016went}, and we write ``postmortem'' for short. A recent interview study~\cite{anandayuvaraj2026learning} finds that no standard exists for what a postmortem must contain, that learning depends on individual engineer effort, and that recurring failures persist through documentation gaps and weak process enforcement, so postmortem quality varies widely. 

Analyzing failures to prevent their recurrence is a core engineering principle that software teams nonetheless apply inconsistently~\cite{anandayuvaraj2024fail}, and a thorough postmortem keeps similar incidents from recurring~\cite{zhou2024aiassistants}. Postmortems also feed incident management automation, so an inconsistent or incomplete postmortem degrades the tooling built on it~\cite{an2024nissist, saha2022mining, goel2024xlifecycle}. Because postmortem quality both matters and varies widely, the practice cannot improve without a way to tell a strong postmortem from a weak one. We therefore need an instrument that grades the analytical rigor of postmortems. Such a measure lets a team focus its effort on poor postmortems, lets researchers test whether quality pays off, and gives downstream tooling a quality signal. Grading hundreds of thousands of postmortems by hand is impractical, so the instrument must be automated.

\begin{figure}[t]
\begin{lstlisting}[style=pmstyle]
Incident 4356xxxxx   Severity 2   Status: Resolved
Title: ServiceA notification QoS below 90% for 10 min..
Impact start: 2023-xx-xx xx:xx UTC
Mitigated:    2023-xx-xx xx:xx UTC

[Root cause]  category: Human Error - Configuration
A certificate issuer was updated via ServiceCert on Oct XX  
without the matching ServiceI authentication config. When
the certificate auto-renewed on Oct XX, service-proxy
calls failed across all environments.

[Mitigation]  ad-hoc
Restarting many nodes throttled ServiceZ Key Vault, which
blocked further restarts. Once throttling cleared, the new
issuer list was rolled out fleet-wide.

[5-Whys]  (excerpt of 16)
Q: Why was the ServiceI config not updated?
A: Issuer updates are uncommon; no manual or automated
   process exists for them.
Q: Why did mitigation take 13.5 hours?
A: AKV throttling, 10-20 min config-pipeline pushes, and
   roles that Autopilot never restarted.

[Action items]  (16 tracked)
- Improve the process for cert-metadata changes
- Add logging on AKV calls and cert errors
- Auto-trigger a Sev 1 on sustained QoS drop
\end{lstlisting}
\vspace{-5pt}
\caption{A postmortem records the timeline, the root cause, the mitigation, the 5-Whys, and other fields. It is one part of the incident record, which also holds the structured fields, the history, and optionally a discussion thread.} \label{fig:postmortem-example}
\vspace{-6pt}
\end{figure}

A cheap, automatic proxy for postmortem quality is to count its filled fields. In Section~\ref{sec:motivation}, we show on a decade of incident records at Microsoft that this does not work, for two reasons. First, the postmortem is not a fixed object. The lesson content migrates across fields, from the root cause description (through 2017) to the 5-Whys table~\cite{ohno1988toyota} (2018 through 2023) to the discussion thread (2024 onward), so a metric keyed to any one field tracks template and authoring conventions rather than analysis quality (Section~\ref{sec:findings:rq1}). Second, a filled field shows only that text was entered, not that the analysis is sound. Trivial proxies therefore cannot measure postmortem quality.

\textbf{We propose PostScore, a quality assessment framework for postmortems.} PostScore scores a postmortem against thirteen dimensions grouped under four FACT pillars (\textbf{F}acts, \textbf{A}nalysis, \textbf{C}larity, \textbf{T}ransfer), each anchored on a \mbox{5-point} Likert scale~\cite{kuutila2026sias}. Each dimension targets a substantive property of the analysis, for example, whether the postmortem cites evidence, describes how the incident was detected, or reasons from the symptom to a root cause. The pillars span from the facts the record states through the lessons it transfers, so the rubric measures a postmortem's quality end to end. Each dimension is scored in an independent LLM call~\cite{li2024llmsjudges} with a three-valued sufficiency gate that separates a score from silence on a dimension. The scores then reduce to a composite.

\textbf{We show that the PostScore quality score is a leading indicator of the incident rate.}
Across ten teams and 36 quarters, a one-Likert-step increase in PostScore quality at quarter $q$ is associated with a 34\% lower incident rate at quarter $q+1$ (Section~\ref{sec:reduction}). This result addresses a gap that Anandayuvaraj et al.~\cite{anandayuvaraj2026learning} identified, that ``there are no established ways to measure the value or effectiveness of such [failure-learning] practices, making this measurement gap itself an open research problem,'' and that ``the feedback cycle from lessons to tangible improvements remains poorly understood.'' PostScore offers one concrete way to measure that value at scale.

We evaluate PostScore as a measurement instrument on a decade of incident records at Microsoft (Section~\ref{sec:pireview-evaluation}). First, on a human-curated dataset of 258 high-severity incidents, PostScore cites evidence consistent with the curated facts on 76\% of items. Second, across three LLM judge families (gpt-5, Grok-4, DeepSeek-R1), the composite is stable (Pearson $r \geq 0.85$) and 7 of 13 dimensions reach good agreement. Third, the dimensions are discriminant, i.e., no pair is excessively correlated. Finally, we apply PostScore to 300 public postmortems from 60 organizations (Section~\ref{sec:casestudy}). Its scores shift with audience and citation norm as the rubric predicts: D1 Evidence floors while D10 Terminology peaks, the inverse of the internal corpus. It also flags contradictions.

We follow a design-science approach~\cite{wieringa2014design}. We diagnose the problem in Microsoft's incident records (Section~\ref{sec:motivation}), design the instrument (Section~\ref{sec:pireview}), and evaluate it on its intended use (Section~\ref{sec:reduction}), its measurement properties (Section~\ref{sec:pireview-evaluation}), and public data (Section~\ref{sec:casestudy}). In summary, our contributions are:
\begin{enumerate}[leftmargin=*,nolistsep]
  \item An empirical study on a decade of postmortem data showing that (1) lessons migrate across fields, so a field-keyed proxy tracks authoring convention rather than quality, and (2) postmortems suffer quality issues such as inconsistencies, shallow analysis, and unexplained jargon.
  \item \textbf{PostScore}, to the best of our knowledge the first LLM-judged framework for incident postmortem quality. Its rubric scores thirteen dimensions under four FACT pillars, each on an anchored 5-point scale in its own judge call, with a three-valued sufficiency gate for missing content.
  \item Evidence that the PostScore composite is a leading indicator of the incident rate. Within a team, a one-step rise at quarter $q$ is associated with a 34\% lower incident rate at quarter $q+1$, where trivial proxies return null estimates.
  \item An evaluation of PostScore as an instrument. It cites evidence consistent with human-curated data, its composite is stable across three LLM families, and it resists order and length biases. On 300 public postmortems, it shifts with audience as predicted and flags verifiable contradictions.
\end{enumerate}

\section{Background} \label{sec:background}

\subsection{Incident Management Platform at Microsoft}
\label{sec:bg:icm}

At Microsoft, incidents are filed in a centralized incident management platform. Each incident is assigned a severity, an owning team, a discussion thread, and a postmortem where one is needed. We call the evidence an incident accumulates its \emph{incident record}, which spans four classes: (1) the structured fields that record severity, status, team, and mitigation source; (2) the history events, which record system and user actions on the incident over its life; (3) the semi-structured postmortem (Figure~\ref{fig:postmortem-example}), including a 5-Whys table and action items; and (4) the \emph{discussion thread} outside the postmortem. At Microsoft, a postmortem is also known as a post-incident review (PIR), and a full incident record spans multiple databases, e.g., the postmortem fields and the 5-Whys table are stored separately. Our study draws on ten years of data from this platform, from 2016-05-01 to 2026-04-30. The platform covers thousands of services and millions of recorded incidents.

\subsection{Key Terminology}
\label{sec:bg:terminology}

An \emph{incident} is an unplanned event that disrupts or degrades a production service and requires a response~\cite{atlassian_incident}. It is recorded with a severity, timestamps, symptoms, and an \emph{owning team}, the team accountable for the incident and its postmortem, which is our unit of analysis in Section~\ref{sec:reduction}. The \emph{severity (Sev)} has a five-level scale from Sev~0 (highest impact, often called Disaster) to Sev~4, and we call any Sev~0--2 incident a \emph{high-severity incident}. The owning team writes a \emph{postmortem}, a record containing root cause, mitigation, timeline, action items, and \emph{5-Whys} questions~\cite{ohno1988toyota}. \emph{Action items} are tracked tasks created after an incident. A team's \emph{incident rate} is the number of high-severity incidents filed against that team per quarter, the outcome we relate to postmortem quality in Section~\ref{sec:reduction}. Its only denominator is time, with no workload exposure such as traffic or deployment volume.
 
\section{Motivation} \label{sec:motivation}

To motivate PostScore, we conduct an empirical study on a decade of incidents to answer two research questions (RQs):
\begin{itemize}[leftmargin=*,nolistsep]
\item RQ1: How did postmortem learning content change?
\item RQ2: How did postmortem quality change over time?
\end{itemize}

\subsection{RQ1: How did postmortem learning content change?} \label{sec:findings:rq1} \label{sec:bg:exploration:lessons}

\begin{figure}[t]
\vspace{-15pt}
\centering
\includegraphics[width=\columnwidth]{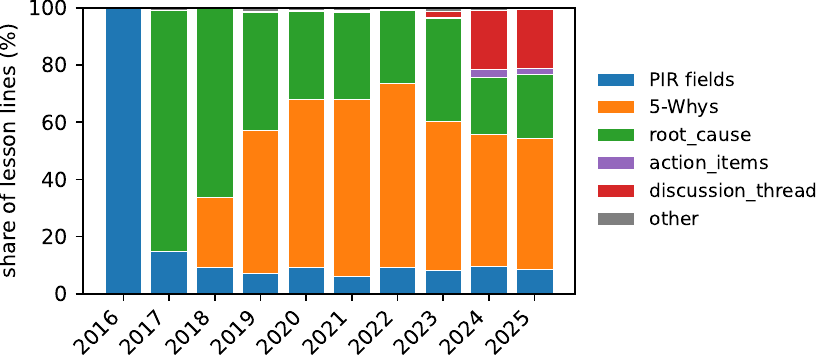}
\vspace{-15pt}
\caption{Share of learning lessons by source field in the last decade.} \label{fig:lessons-source-mix}
\vspace{-10pt}
\end{figure}

Postmortems contain lessons relevant to downstream AIOps tasks, such as incident detection~\cite{chen2026stratus}, diagnosis~\cite{pham2026torai, pham2026graph}, and mitigation~\cite{chen2025aiopslab}.
However, learning scatters across the incident records at Microsoft, and a recent study~\cite{anandayuvaraj2026learning} finds that ``failure knowledge was scattered, making them difficult to locate and as a result, inconsistently used and often overlooked.'' To confirm this, we sample 3{,}000 incidents from the last 10 years, spanning 1{,}152 teams and 526 products. We use gpt-5 to read each incident's record, including `postmortem fields', `5-whys table', `root cause', `action items', and `discussion thread', following~\cite{anandayuvaraj2024fail, bo2024chatbr}. It extracts every lesson statement, such as a learning note or what-went-well remark. For example, extracted lessons read ``we should have been monitoring directly at the logs level'', ``we were unaware that our monitoring was failing to fire the alert, we need to improve the monitoring of our monitoring system to ensure it is healthy'', and ``we need to increase our sense of urgency once we realize the severity and bring as many folks and distribute tasks''. Each lesson carries the location it was quoted from. Figure~\ref{fig:lessons-source-mix} groups lessons into six sources. We observe: 

\textbf{(1) Lessons are scattered across different fields.} Through 2017, the `PIR fields' and the `root cause' field carry all the lesson text. From 2018 through 2023, the `5-Whys' dominates, climbing from 24\% in 2018 to 50\% in 2019, peaking near 64\% in 2022. From 2024, the `discussion thread' rises as a third field at 21\% learning share in 2024 and 2025. A prose lesson states one thing and stops, for example ``we do not support (quick) rollback in ServiceS''. The 5-Whys records a deeper reasoning chain. One incident reads ``the cache service started crashing'' (Q1), ``because it cannot cache objects larger than its size limit'' (Q2), ``because it did not prevent caching in this unsupported scenario'' (Q3), ``a recent change in the host agent inadvertently disabled the check'' (Q4), and ``the platform prevents large data disks from being cached, but not OS disks'' (Q5), walking the symptom down to the root cause. The discussion thread carries the learning as scattered operational turns, such as ``fixing duplicate certificate issues'' and ``move all object-s calls to a common library''. These sources therefore have different granularities. The `root cause' field names a single cause per incident, the `5-Whys' table records a causal chain of up to five steps, and the `discussion thread' disperses the learning across many turns. 

\observation{\textbf{Finding 1 (RQ1).}
Lesson text shifted from prose fields (through 2017) to the 5-Whys table after 2018. From 2024 onward, lesson text began migrating into the discussion thread.}

Despite the shifts, every postmortem's goal stays the same. Each one exists for engineers to learn from a failure and act on it, so the system is less likely to fail the same way again. That goal is served wherever the learning is recorded with enough depth, though the location varies with team conventions. What matters is whether an engineer dug into the failure to understand and act on it, not whether text was entered under a field. 
This motivates PostScore, which measures postmortem quality wherever the learning lives.

\subsection{RQ2: How did postmortem quality change over time?} \label{sec:findings:rq2}

We now examine how postmortem quality varies across the corpus and over the decade. Lacking an existing instrument, we apply PostScore itself (Section~\ref{sec:pireview}). RQ2 is therefore exploratory, and its findings depend on the instrument we evaluate in Sections~\ref{sec:reduction} and~\ref{sec:pireview-evaluation}. We score the same 3{,}000 incidents sampled in RQ1, and each postmortem receives a 1 (Very Poor) to 5 (Very Good) score on every dimension. Figure~\ref{fig:postmortem-quality-by-year} presents the quality score by year. We observe that:

\begin{figure}[t]
\vspace{-15pt}
\centering
\includegraphics[width=0.85\columnwidth]{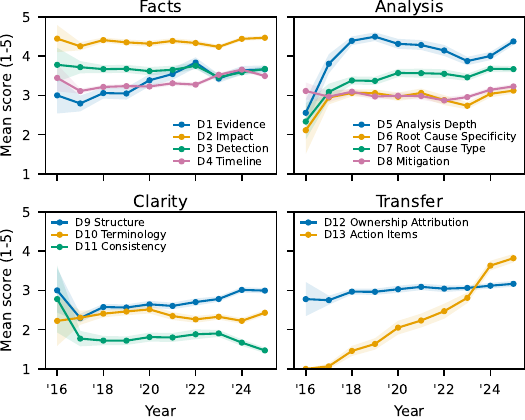}
\vspace{-10pt}
\caption{Per-year mean postmortem quality score over 10 year period. Bands are normal-approximation 95\% confidence intervals on the per-year mean.} \label{fig:postmortem-quality-by-year}
\vspace{-10pt}
\end{figure}

\textbf{(1) Quality rose over the decade, but unevenly.}
The Facts pillar (D1--D4) holds a 3.47 to 3.83 band on the per-dimension average, and the Analysis pillar (D5--D8) climbs from its 2016 start into a 3.20 to 3.60 band. D1 Evidence rises from 2.79 in 2017 to a 3.84 peak in 2022, and D5 Analysis Depth holds the highest score among the Analysis dimensions after 5-Whys adoption. Postmortems grew more thorough, even as the lesson text moved between fields (RQ1). However, D6 Root Cause Specificity never clears the rubric midpoint, and D11 Consistency declines. The overall rise tells a team that postmortems improved, but not where they still fail.

\textbf{(2) The quality issues require a better measurement.}
The clearest failures hide behind filled-but-empty postmortems. One high-severity postmortem answers the root cause, the prevention plan, and the test plan with the same ``see IC3 PM''. Another fills the root cause field with ``We do not know why the [service] stopped'' and records the fix as restarting it. Many others state the root cause as ``unknown'' or ``TBD''. Every field may be filled, so a proxy that counts filled fields scores them complete, although the analysis is absent. PostScore marks D1 Evidence poor on 25.1\% of postmortems (8.0\% name no log, metric, or change record), D6 Root Cause Specificity poor on 19.3\% (often a guess or a bare category), and D5 Analysis Depth silent on 11.4\% (the postmortem records no diagnosis).

\observation{\textbf{Finding 2 (RQ2).}
The poor-quality mass sits in the dimensions that demand analytical substance, such as evidence citation (25\% poor), root cause specificity (19\% poor), and analysis depth (silent on 11\%). Many postmortems fill every field yet record no analysis, so a field-counting proxy scores them complete.}

\textbf{(3) Postmortems stay inconsistent and full of unexplained jargon.}
Postmortems are surprisingly inconsistent. D11 Consistency is the lowest-scoring dimension, and it declined from 2.78 in 2016 to 1.47 in 2025. A D11 failure is a postmortem whose pieces tell different stories, as the summary, the structured fields, and the 5-Why table are written at different times and never reconciled. In one high-severity postmortem, the summary states ``these were fixed as we rolled forward'' while the mitigation records ``Rolled back'', and the how-fixed field says ``Fixed with Ad-Hoc steps''. 

This inconsistency follows from how postmortems are written. An interview study of failure learning finds the practice ``informal, ad-hoc, and inconsistently integrated'', with lessons ``often confined to individual memory, undocumented conversations, or informal mentorship'' rather than the written record~\cite{anandayuvaraj2026learning}. Much of the understanding stays with the people who responded, or lands in revised tests and procedures that the postmortem never links to. No step asks an author to reconcile the fields, and no incentive rewards doing so. A human reader may tolerate the contradictions, but the AIOps tooling trained on these data cannot. Inconsistent and conflicting data can substantially degrade LLM systems~\cite{xu2024knowledge, wang2025conflicting}. 

Postmortems are written in the team's internal vocabulary. D10 Terminology never left a 2.22--2.52 band. Many postmortems carry unexplained acronyms and codenames that a reader outside the team cannot follow. One postmortem that scored 2 on D10 attributes an outage to ``XSTS2.0 rolling new issuer certificates'' and notes that ``Jackpot was getting a bunch of unauthorized response'', naming internal systems such as XSTS2.0, Jackpot, and ServiceErrorsMonitor without definition. These terms are familiar within the team but opaque to any external reader, whether human or machine. 

Both failure modes need an automated instrument that flags inconsistencies and undefined terms for authors, reviewers, and LLM systems that filter low-quality training records.

\observation{\textbf{Finding 3 (RQ2).}
Postmortems contradict themselves and lean on unexplained jargon, which a human reader may tolerate but the AIOps tooling trained on these data cannot. We therefore need a quality instrument that flags issues for downstream usage.}

\section{PostScore: Our Proposed Instrument} \label{sec:pireview}

\begin{figure*}[t]
\vspace{-10pt}
\centering
\includegraphics[width=\textwidth]{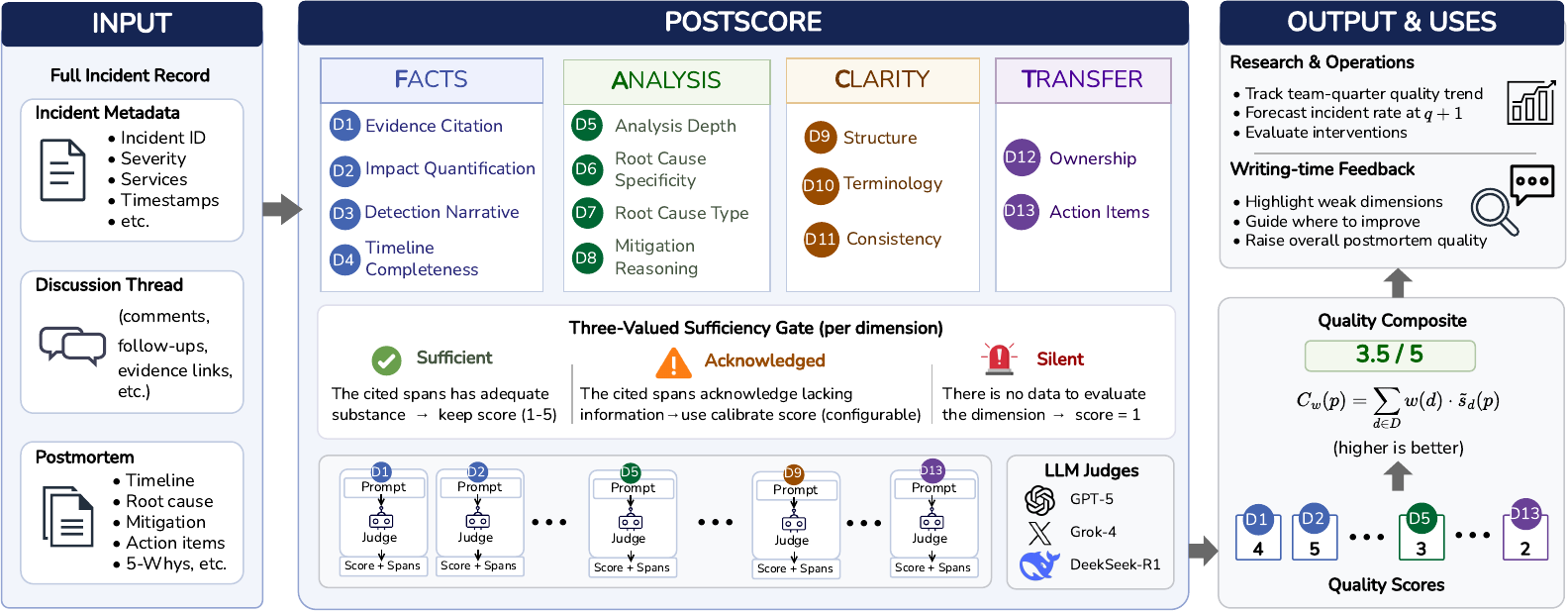}
\vspace{-15pt}
\caption{Overview of PostScore. PostScore receives a full incident record, including postmortem and discussion thread. The framework evaluates the record against a 13-dimension rubric organized under the FACT pillars. Each dimension is scored by an LLM judge under a three-valued sufficiency gate. The resulting quality scores can be used for downstream tasks such as writing-time feedback and analysis of operational outcomes.}
\label{fig:pireview-overview}
\vspace{-10pt}
\end{figure*}

We propose PostScore to measure \emph{postmortem quality}, the quality of a team's analysis of an incident. Because that analysis has migrated out of the postmortem fields and across the surrounding record (RQ1), we design PostScore to read the full incident record, the postmortem and its discussion thread. PostScore grades the substance of the analysis rather than the presence of a field, along thirteen dimensions under the FACT pillars, each judged in an independent LLM call under a sufficiency gate (Figure~\ref{fig:pireview-overview}).

\subsection{Rubric design}
\label{sec:pireview:rubric}

We propose the FACT pillars (\textbf{F}acts, \textbf{A}nalysis, \textbf{C}larity, and \textbf{T}ransfer), under which we organize thirteen dimensions. The dimensions come from studies of failures and postmortems~\cite{sillito2020failures,amusuo2022reflections,anandayuvaraj2026learning} and from industry incident management guides~\cite{google2016sre,pagerduty_postmortem,atlassian_incident,aws_coe}, and each dimension below cites its sources. General quality frameworks for documentation~\cite{treude2020}, requirements~\cite{frattini2023}, and data~\cite{wang1996} shaped the design rather than individual dimensions, namely the grouping of dimensions into pillars, the composite (Section~\ref{sec:pireview:composite}), and the validation plan (Section~\ref{sec:pireview-evaluation}). Of the dimensions, D1, D5, and D9--D13 apply to any written failure analysis, including project retrospectives, while D2--D4 and D6--D8 assume an operational incident with an impact window, detection, root cause, and mitigation.

\textit{\textbf{F}acts pillar} includes four dimensions that ground the postmortem in evidence the incident actually produced.
\begin{itemize}[leftmargin=*,nolistsep]
  \item \textbf{D1 Evidence citation~\cite{google2016sre,pagerduty_postmortem}.} Does the postmortem name the data sources (e.g., logs, metrics, dashboards, change records) that establish impact, trigger, and mechanism, with identifiers sufficient for a future reader to retrieve them?
  \item \textbf{D2 Impact quantification~\cite{anandayuvaraj2024fail,sillito2020failures}.} Is the user or service impact scoped (tenants, regions, services), measured (numeric counts or rates), and time-bounded?
  \item \textbf{D3 Detection narrative~\cite{google2016sre,atlassian_incident}.} Is the detection event described, naming who or what first surfaced the incident, what signal fired, and how long the fault went undetected?
  \item \textbf{D4 Timeline completeness~\cite{google2016sre,atlassian_incident,sillito2020failures,anandayuvaraj2024fail}.} Are the lifecycle phases (e.g., detection, triage, diagnosis, mitigation) timestamped and described sufficiently? 
\end{itemize}

\textit{\textbf{A}nalysis pillar} consists of four dimensions assessing the causal and remediation reasoning the postmortem records.
\begin{itemize}[leftmargin=*,nolistsep]
  \item \textbf{D5 Analysis depth~\cite{google2016sre,amusuo2022reflections}.} Does the incident analysis move from association (symptom) through intervention (root cause) to counterfactual (preventive mechanism)?
  \item \textbf{D6 Root cause specificity~\cite{google2016sre,aws_coe}.} Is the root cause stated as a concrete fault mechanism from trigger to impact, rather than a category or a vague summary?
  \item \textbf{D7 Root cause type~\cite{amusuo2022reflections}.} Does the postmortem assign the incident to a documented category (code defect, external dependency, infrastructure, configuration, etc.)?
  \item \textbf{D8 Mitigation reasoning~\cite{google2016sre,aws_coe}.} Does the postmortem explicitly describe how the mitigation resolves the incident, and name a concrete artifact (e.g., PR identifier, deploy id)?
\end{itemize}

\textit{\textbf{C}larity pillar} has three dimensions assessing whether the postmortem communicates clearly, each scoring one facet.
\begin{itemize}[leftmargin=*,nolistsep]
  \item \textbf{D9 Structure~\cite{treude2020,google2016sre}.} Is the postmortem organized so a reader can navigate from impact to cause to mitigation without re-tracing the page, or is it blocked by missing sections, or content placed under the wrong heading?
  \item \textbf{D10 Terminology~\cite{treude2020,google2016sre}.} Are the technical terms, service names, and acronyms the postmortem uses either standard within the organization or defined on first use, so an external reader is not blocked by unexplained jargon?
  \item \textbf{D11 Consistency~\cite{treude2020,google2016sre}.} Does the narrative prose agree with the structured fields it summarizes (the lifecycle timeline, the impact block, and the action-item list), without contradictions a reader has to reconcile?
\end{itemize}

\textit{\textbf{T}ransfer pillar} has two dimensions assessing whether the learning is transferred to actionable and useful repair items.
\begin{itemize}[leftmargin=*,nolistsep]
  \item \textbf{D12 Ownership attribution~\cite{anandayuvaraj2026learning}.} Does the postmortem name who owns the fault, who responded to the incident, and who is on for follow-up, pointing to a specific owner (e.g., a team, an engineer, on-call rota, or escalation path)?
  \item \textbf{D13 Action items~\cite{google2016sre,aws_coe}.} Are repair or prevention items tracked with an owner, a completion criterion, and a link to the change artifact (e.g., pull request, deployment)?
\end{itemize}

\noindent \textbf{Conceptual distinctness of the dimensions.}
Each dimension measures one construct, so per-dimension scores can be combined without double-counting a property. This is the discriminant-validity requirement of measurement theory~\cite{campbell1959convergent, henseler2015htmt}. Sadler states the same requirement for rubric-based assessment as a necessary condition for a discrete criterion system, that the criteria represent properties ``different from those signified by the other criteria, taken singly or together''~\cite{sadler2009}. RQ7 tests this assumption empirically (Section~\ref{sec:pireview-evaluation:within-rubric}).

\subsection{Scoring procedure}
\label{sec:pireview:scoring}

Let $\mathcal{P}$ be the set of postmortems in the corpus and let $D = \{d_1, \dots, d_K\}$ with $K = 13$ denote the rubric dimensions. For each dimension $d \in D$ we provide an anchor prompt $\pi_d : \mathcal{P} \to \mathcal{M}$ that renders a postmortem $p$ into an LLM input together with the dimension's anchor table and JSON output schema, where $\mathcal{M}$ is the space of message lists the LLM accepts. An LLM judge $J : \mathcal{M} \to S \times G \times \mathcal{J} \times \mathcal{C}$ maps each input to a tuple $(s, g, j, c)$ where $s \in S = \{1, \dots, 5\}$ is the Likert score, $g \in G = \{\textsc{sufficient}, \textsc{silent}, \textsc{acknowledged}\}$ is the sufficiency state, $j \in \mathcal{J}$ is a short natural-language justification~\cite{mayfield2024evaluation}, and $c \in \mathcal{C}$ is a finite list of verbatim substrings of the postmortem text that ground the score~\cite{gao2023enabling}. For each $(p, d) \in \mathcal{P} \times D$ the judge is invoked separately on $\pi_d(p)$, so no other dimension's prompt or response is visible to the call that scores $d$. Per-question independence follows the LLM-Rubric design~\cite{hashemi2024}, and emitting a Likert score with a short rationale follows established practice~\cite{zheng2023judging,liu2023geval}. 

A dimension can go unmet for two very different reasons, and a faithful instrument must record which. One postmortem leaves the dimension unaddressed, for example writing only ``the issue was investigated''. Another states plainly that the information does not exist and points to a tracked follow-up, for instance ``the telemetry was down during the incident window, tracked in issue \#3421''. Both leave the dimension unmet, but only the second is an honest disclosure that aids future response, so scoring the two alike would penalize candor and reward silence. PostScore records this distinction in the sufficiency state $g$, which the judge emits alongside the raw score $s$, and the gate overrides $s$ to produce the reported score $\tilde{s}$ that feeds all downstream aggregates:
\[
  \tilde{s}(s, g) = \begin{cases}
    s & g = \textsc{sufficient}, \\
    s_{\min} & g = \textsc{silent}, \\
    s_{\textsc{cal}} & g = \textsc{acknowledged},
  \end{cases}
\]
where $s_{\min} = 1$ is the lowest score and $s_{\textsc{cal}}$ is the calibrated score reserved for the \textsc{acknowledged} state. An adopter sets $s_{\textsc{cal}}$ to match the purpose of the scoring. A manager may set it high to reward teams for writing candid postmortems, so an honest acknowledgment counts as strong practice. A researcher who builds a benchmark may set it low to filter out records whose information is acknowledged as missing. By default, we floor $s_{\textsc{cal}}$ unless stated otherwise.

\subsection{Quality composite}
\label{sec:pireview:composite}

The per-dimension scores tell a team where a postmortem is strong or weak so the team can improve it while writing. Most downstream tasks, however, need a single comparable number. Tracking quality across the decade, anticipating a team's next-quarter incident rate (Section~\ref{sec:reduction}), and showing an author one quality figure at writing time all rank postmortems against one another, which a thirteen-dimensional vector does not support directly. PostScore therefore reduces the $K=13$ scores to one composite per postmortem, with a weight function that lets each application choose which dimensions count.

Let $\tilde{s}_d(p) \in [1, 5]$ denote the gated dimension-$d$ score on postmortem $p$ and let $w : D \to [0, 1]$ with $\sum_{d \in D} w(d) = 1$ be a weight function. The composite score of $p$ under $w$ is
\[
  C_w(p) = \sum_{d \in D} w(d) \cdot \tilde{s}_d(p) \in [1, 5],
\]
and the aggregate over a window $P \subseteq \mathcal{P}$ (for example, a team-quarter cell) is $\bar{C}_w(P) = |P|^{-1} \sum_{p \in P} C_w(p)$.

The weight function $w$ and its support $D' = \{d \in D : w(d) > 0\}$ are the choices that adapt the composite to an application. By default, we use a uniform mean over a chosen subset, with $w(d) = 1/|D'|$ on $D'$, which established software-quality frameworks use~\cite{wang1996,treude2020}. Users may instead set $w$ through expert consensus, as in~\cite{moher2010,prisma2020,consort2010}. In this paper, the composite is the uniform mean of D1 Evidence, D5 Analysis depth, and D6 Root cause specificity, the three dimensions that demand analytical substance (Finding~2).

\noindent \textbf{Reproducibility.} Each call carries the full text and the dimension's prompt and returns a JSON object with the score, sufficiency state, justification, and cited spans. The same prompts run across the three judges with default settings.

\noindent \textbf{Cost.} Scoring one incident takes thirteen LLM calls, one per dimension. With the gpt-5 tokenizer, an incident averages $46$K input and $2.3$K output tokens, about \$$0.08$ at gpt-5 list pricing.

\section{PostScore as a Leading Indicator of Incident Rates} \label{sec:reduction}

\subsection{RQ3: How is PostScore related to future incident rates?} \label{sec:findings:rq3}

We test whether a team's quality at quarter $q$ predicts its incident rate at $q+1$. Following prior work~\cite{imai2021use, wooldridge2010econometric}, we use a two-way log-linear fixed-effects panel regression.

\subsubsection{Model Construction}

Let $y_{i,q+1}$ be team $i$'s incident rate at quarter $q+1$ and $x_{i,q}$ its PostScore composite at quarter $q$. The naive starting point regresses one on the other,
\begin{equation}
  \log y_{i,q+1} = \alpha + \beta \, x_{i,q} + \varepsilon_{i,q}.
  \label{eq:naive}
\end{equation}
The log outcome makes the model log-linear, so $\beta$ reads multiplicatively. A one-step increase in the composite multiplies the next-quarter rate by $\exp(\beta)$, a change of $\exp(\beta) - 1$ percent. Each step of quality thus shifts the incident rate by the same proportion rather than the same count, which suits teams whose baselines differ by orders of magnitude.

\noindent \textbf{Adding quarter fixed effects.}
Equation~\eqref{eq:naive} is confounded by anything that moves all teams at once. Suppose the platform experiences a supply chain attack in one quarter. Every team's incident count moves that quarter, regardless of how well anyone wrote postmortems the quarter before. The fix is using a quarter fixed effect $\tau_{q+1}$, one intercept per quarter, which absorbs every shock shared by all teams in the same quarter,
\begin{equation}
  \log y_{i,q+1} = \beta \, x_{i,q} + \tau_{q+1} + \varepsilon_{i,q}.
  \label{eq:quarterfe}
\end{equation}

\noindent \textbf{Adding team fixed effects.}
Equation~\eqref{eq:quarterfe} is still confounded by stable differences between teams. A disciplined team may both write thorough postmortems and run reliable services year after year. Comparing across teams, quality and incident rate then correlate even if the postmortems cause nothing, and the correlation merely rediscovers which teams are disciplined. The fix is using a team fixed effect $\alpha_i$, one intercept per team, which absorbs every time-invariant team characteristic (team size, team seniority, service criticality, operational discipline),
\begin{equation} \label{eq:panel}
\log y_{i,q+1} = \beta \, x_{i,q} + \alpha_i + \tau_{q+1} + \varepsilon_{i,q}.
\end{equation}
Under Equation~\eqref{eq:panel}, $\beta$ is identified by within-team variation alone. It answers whether the same team has fewer incidents in the quarter after its postmortems score above its own norm.

\begin{table}[t]
\vspace{-10pt}
\centering
\caption{Estimates of $\beta$ across specifications} \label{tab:rq3-panel}
\vspace{-10pt}
\footnotesize
\setlength{\tabcolsep}{3pt}
\resizebox{\columnwidth}{!}{%
\begin{tabular}{@{}lcccr@{}}
\toprule
Specification & $\beta$ & Rate change & 95\% CI & $p$ \\
\midrule
\multicolumn{5}{@{}l}{\textit{PostScore composite at $q$, incident rate at $q+1$}} \\
Equation~\ref{eq:naive} (no FE) & $-0.773$ & $-54\%$ & $[-1.351, -0.195]$ & $0.0088$ \\
Equation~\ref{eq:quarterfe} (quarter FE) & $-0.454$ & $-37\%$ & $[-1.153, +0.244]$ & $0.20$ \\
\rowcolor{postscoreblue}
\textbf{Equation~\ref{eq:panel}} & $\mathbf{-0.414}$ & $\mathbf{-34\%}$ & $\mathbf{[-0.626, -0.202]}$ & $\mathbf{0.00013}$ \\
With same-quarter log count & $-0.360$ & $-30\%$ & $[-0.569, -0.151]$ & $0.0007$ \\
\addlinespace
\multicolumn{5}{@{}l}{\textit{Count models, count at $q+1$ ($\beta$ is log-IRR)}} \\
Negative-binomial FE & $-0.407$ & $-33\%$ & $[-0.589, -0.224]$ & $1.2\mathrm{e}{-}5$ \\
Poisson FE & $-0.289$ & $-25\%$ & $[-0.745, +0.168]$ & $0.22$ \\
\addlinespace
\multicolumn{5}{@{}l}{\textit{Mechanical proxies at $q$, incident rate at $q+1$}} \\
Five-whys-filled rate & $+0.086$ & $+9\%$ & $[-0.536, +0.708]$ & $0.79$ \\
Action items per incident & $-0.116$ & $-11\%$ & $[-0.632, +0.399]$ & $0.66$ \\
Time-to-terminal-Status p50 & $+0.0005$ & $+0.1\%$ & $[-0.0015, +0.0025]$ & $0.62$ \\
\bottomrule
\end{tabular}%
}

\vspace{2pt}
{\footnotesize (*) The rate-change reports $\exp(\beta){-}1$, the implied percentage change in $q+1$ per one-step quality increase (negative is a lower rate).}
\vspace{-10pt}
\end{table}

\noindent \textbf{Data Fitting.}
We randomly selected five teams with high incident volume and five teams with high field-fill rates. We fit Equation~\eqref{eq:panel} on an unbalanced panel of 214 team-quarter data points from these 10 teams over 36 quarters, after dropping cells with fewer than 5 incidents and $q+1$ cells off the window edge. The incident rate is computed on the full population of a team-quarter's incidents, while the composite is computed on 6{,}234 incidents randomly sampled from these teams. Table~\ref{tab:rq3-panel} presents the results together with every refit reported below.

\subsubsection{Results}

\noindent \textbf{One-Likert-step increase on PostScore quality at $q$ is associated with a 34\% lower incident rate at $q+1$.}
The two-way fixed-effects estimate $\beta$ is $-0.414$%
, corresponding to a 34\% lower next-quarter incident rate per one-step increase in the team-quarter quality composite, i.e., $\exp(-0.414) - 1$. One explanation is that teams that write deeper analyses also act on them, so the learning shows up as fewer incidents one quarter later. Another is that both follow from something that changes within a team over time, such as growing engineering maturity, which the fixed effects do not absorb. Our data cannot separate the two, so we report an association rather than an effect of postmortem quality.

\noindent \textbf{The association is robust.} 
First, besides the log-linear model, we refit with a negative-binomial fixed-effects count model since the incident counts are overdispersed, and recover an incidence rate ratio of $0.67$ ($-33\%$, $p<10^{-4}$), matching the log-linear estimate. A Poisson fixed-effects fit also agrees in direction and magnitude with $-25\%$. Second, a lead test that places the quality composite at $q$ against the incident rate at the \emph{prior} quarter $q-1$ returns a null estimate ($p = 0.20$), and the longer $q{+}2$ and $q{+}4$ lags are null as well, so the association concentrates at the immediate next quarter rather than reflecting a backward coupling. Third, the estimate survives adding a team-specific linear trend ($\exp(\beta) - 1 = -38\%$, $p < 10^{-5}$), so it is identified off deviations from each team's own trajectory rather than a shared drift. Fourth, controlling for the team's same-quarter log incident count, a time-varying proxy for its current exposure, leaves a $-30\%$ estimate ($\beta = -0.360$, $p = 0.0007$). Because the panel has only ten teams, we re-test this coefficient with a wild cluster bootstrap on team, which gives $p = 0.021$, larger than the analytic value but still below $0.05$. Fifth, the result does not hinge on the composite weighting. Dropping any one dimension from the composite leaves the estimate in a $-30\%$ to $-33\%$ band.

\observation{\textbf{Finding 4 (RQ3).}
A one-step increase in the PostScore quality at quarter $q$ is associated with a 34\% lower incident rate at $q+1$, making PostScore a leading indicator of incident rate.}

\vspace{-5pt}
\subsection{RQ4: Are simple proxies associated with incident rates?}
We refit the regression with three cheaper proxies in place of the composite. The five-whys-filled rate measures whether a team poses why questions and answers them, the action-items-per-incident mean whether it turns lessons into tracked work, and the action-item time-to-terminal p50 how fast it acts on them. We test whether any is associated with fewer incidents.

Table~\ref{tab:rq3-panel} shows that all three proxies are null ($p = 0.79$, $0.66$, and $0.62$). Filling fields and creating action items is not the same as writing analyses with cited evidence and depth. Engineers may fill the fields only to satisfy internal enforcement. The ritual of writing postmortems varies widely across teams, so simple proxies cannot capture its quality. These proxies count easily inflated quantities, whereas raising the PostScore composite requires writing the analysis itself.

\observation{\textbf{Finding 5 (RQ4).}
Refitting the regression with the three mechanical proxies (five-whys-filled rate, action-items-per-incident, action-item time-to-terminal) returns null estimates on incident rate.}

\vspace{-2pt}
\section{PostScore Evaluation} \label{sec:pireview-evaluation}
\vspace{-2pt}

We evaluate PostScore as a quality measurement instrument through three RQs, following established practice for comparable scoring frameworks~\cite{wang1996,treude2020,frattini2023}:
\begin{itemize}[leftmargin=*,nolistsep]
  \item \textbf{RQ5:} How well does the evidence PostScore cites agree with human-curated incident facts?
  \item \textbf{RQ6:} How consistently does PostScore score across independent LLM judge families?
  \item \textbf{RQ7:} How well do the rubric's own dimensions discriminate from one another?
\end{itemize}

\begin{table}[h]
\vspace{-8pt}
\centering
\caption{PostScore grounding evaluation (*).} \label{tab:pireview-grounding}
\vspace{-8pt}
\resizebox{\columnwidth}{!}{%
\begin{tabular}{lrrrrr}
  \toprule
  Dimension & $n$ & Agree & Partial & Contra. & Absent \\
  \midrule
  D1 Evidence              & 87  & 36\% & 41\% &  5\% & 17\% \\
  D2 Impact               & 191 & 30\% & 44\% & 10\% & 10\% \\
  D6 Root cause specificity& 178 & 44\% & 26\% &  7\% & 19\% \\
  D7 Root cause type       & 105 & 59\% &  7\% & 28\% &  6\% \\
  D8 Mitigation reasoning  & 147 & 52\% & 35\% &  4\% &  5\% \\
  D12 Ownership attribution & 158 & 71\% & 10\% & 16\% &  2\% \\
  \bottomrule

\end{tabular}}

\vspace{2pt}
{\footnotesize (*) The human-curated dataset only has data for 6/13 dimensions.}

\vspace{-8pt}
\end{table}

\subsection{RQ5: How well does PostScore's cited evidence agree with human-curated facts?}
\label{sec:pireview-evaluation:grounding}

RQ5 checks whether the evidence PostScore cites matches the facts that engineers extracted from the same incidents, using an internal dataset of human-verified incident facts. Each entry contains the root cause team, the change type, the root cause description, the mitigation, and the impact. The dataset has 258 incidents and was curated to evaluate AIOps tasks. We score these incidents with PostScore and compare its cited spans with the curated facts. PostScore cites verbatim text, whereas the engineers usually rephrased it for their evaluation purpose. We use an LLM to label each comparison as \emph{agree} when the cited span states the same fact as the curated entry, \emph{partial} when it overlaps but is less specific, \emph{contradict} when it states a fact that conflicts with the entry, and \emph{absent} when PostScore cited nothing relevant. We use three LLM families (gpt-5, Grok-4, and DeepSeek-R1) and select by majority vote. The three judges returned a unanimous label on 64\% of items and a two-judge majority on 32\%. We discard the remaining 4\%, where all three families returned different labels. Table~\ref{tab:pireview-grounding} shows the per-dimension results, and we observe: 

\textbf{(1) PostScore cited spans are consistent with the human-curated dataset on 76\% of items (48\% in full agreement and 28\% partial)}. Agreement is strongest on D8 Mitigation reasoning, where 87\% of incidents agree or partially agree. PostScore contradicts the human-curated dataset on 11\% of items. The contradictions concentrate in D7 Root cause type and D12 Ownership attribution. We manually inspected the contradictions and absent cases and found that in many of them the curated fact is absent from the incident record. For example, on one incident the curated entry names ``Exchange\textbackslash Core Auth'' as the owning team, but that team appears nowhere in the record, whose narrative and ownership fields both name ``EXCHANGE\textbackslash Transport'', exactly the team PostScore cites. On another, the curated entry states ``Auto mitigated, no root cause found'', while the postmortem identifies ``cross-forest domain controller connection timeouts'', the cause PostScore cites. In these cases, PostScore cites what the record says, so the contradiction reflects a gap between the curated entry and the postmortem, not a PostScore citation error.

\observation{\textbf{Finding 6 (RQ5).}
On 258 high-severity incidents in a human-curated dataset, PostScore's cited evidence is consistent with the curated dataset on 76\% of items. On inspection, many contradictions arise because the curated fact is absent from, or conflicts with, the incident record.}

\textbf{(2) PostScore reflects the postmortem faithfully, matching the anchor when the postmortem records the fact and flagging the gap when it does not.} D3, D4, and D13 have no human-curated counterpart, so we check them against the incident records. D4 agrees with the timestamps on 99\% of incidents and D13 with the action-item list on 100\%. D3 shows a 32\% narrative gap, which is a gap in the postmortems rather than in PostScore. On one postmortem in three the incident record carries a detection signal the narrative omits, and PostScore scores that omission correctly, the under-coverage of detection that a prior study also reports~\cite{sillito2020failures}. 

\observation{\textbf{Finding 7 (RQ5).}
PostScore's cited spans agree with the timeline and action items on 99--100\% of incidents and flag the 32\% of postmortems that omit detection signals.}

\subsection{RQ6: How consistent is PostScore across LLM families?} \label{sec:pireview-evaluation:kappa}
\vspace{-3pt}

Following~\cite{bavaresco2024llms, li2024llmsjudges}, we test PostScore's robustness across LLM families. We run PostScore with three families (gpt-5, xAI Grok-4 and DeepSeek-R1) on the 3{,}000 RQ1 incidents. We use these three because they were the models approved for internal incident data at Microsoft and come from three independent vendors, which reduces single-family bias. Following prior studies~\cite{chaparro2017detecting, bosu2015characteristics}, we use Cohen's quadratic-weighted $\kappa$~\cite{cohen1968weighted} to measure how far two judges agree beyond chance, giving partial credit when the judges assign adjacent scores. Krippendorff's $\alpha$~\cite{krippendorff2011computing} extends the same idea to all three judges. We read $\kappa$ on the Landis-Koch scale~\cite{landis1977measurement}, where $\kappa \geq 0.61$ is ``good agreement'', and treat $\alpha \geq 0.70$ as the reliability threshold. Table~\ref{tab:eq2-agreement} shows the results:

\begin{table}
\vspace{-10pt}
\centering
\caption{Cross-judge agreement per dimension.} \label{tab:eq2-agreement}
\vspace{-8pt}
\resizebox{0.8\columnwidth}{!}{%
\begin{tabular}{llrrr}
  \toprule
  Pillar & Dimension & $\kappa$ & w/1 & $\alpha$ \\
  \midrule
  \multirow{4}{*}{\textit{Facts}}
    & D1 Evidence       & 0.76 & 86\%  & 0.73 \\
    & D2 Impact                   & 0.55 & 86\%  & 0.46 \\
    & D3 Detection                & 0.67 & 89\%  & 0.62 \\
    & D4 Timeline                 & 0.89 & 100\% & 0.91 \\
  \midrule
  \multirow{4}{*}{\textit{Analysis}}
    & D5 Analysis depth & 0.76 & 96\%  & 0.74 \\
    & D6 Root cause specificity & 0.71 & 89\% & 0.71 \\
    & D7 Root cause type          & 0.51 & 95\%  & 0.44 \\
    & D8 Mitigation               & 0.66 & 97\%  & 0.67 \\
  \midrule
  \multirow{3}{*}{\textit{Clarity}}
    & D9 Structure                & 0.27 & 79\%  & 0.10 \\
    & D10 Terminology             & 0.17 & 87\%  & 0.20 \\
    & D11 Consistency             & 0.11 & 56\%  & 0.07 \\
  \midrule
  \multirow{2}{*}{\textit{Transfer}}
    & D12 Ownership               & 0.44 & 97\%  & 0.48 \\
    & D13 Action items            & 0.95 & 99\%  & 0.95 \\
  \bottomrule
\end{tabular}}

\vspace{2pt}
{\footnotesize (*) $\kappa$ is the median pairwise Cohen's $\kappa$ over the three judge pairs. ``w/1'' is the share of judge-pair scores within one point. $\alpha$ is pooled over all judges.}
\vspace{-8pt}
\end{table}

\textbf{(1) The judges agree on the composite and on the most objective dimensions, but not on Clarity.} On the composite, the three judge pairs reach Pearson $r$ between $0.85$ and $0.90$, and its dimensions reach median $\kappa$ of $0.71$ to $0.76$. Across all 39 (dimension, judge-pair) combinations, $\kappa$ reaches good agreement on 22, with a median of $0.65$. Agreement is strongest on D4 Timeline and D13 Action items, at $\kappa$ up to $0.95$. D2 Impact, D7 Root cause type, and D12 Ownership sit at moderate agreement with median $\kappa$ between $0.44$ and $0.55$, and the Clarity dimensions D9--D11 at low agreement.

\observation{\textbf{Finding 8 (RQ6).}
The PostScore composite is stable across the three tested LLM families ($r \geq 0.85$), and 7 of 13 dimensions reach Landis-Koch good agreement (median $\kappa \geq 0.61$). D2, D7, and D12 reach moderate agreement, and the Clarity dimensions D9--D11 are judge-dependent, so we treat them as advisory.}

\textbf{(2) The judges suffer the high-agreement-low-$\kappa$ paradox.} Table~\ref{tab:eq2-agreement} also reports the share of incidents on which two judges score within one point. On D10, the judges land within one point on $87\%$ of incidents, yet $\kappa$ stays at $0.17$. The scores concentrate in a few bands (e.g., the lowest bands on D10), and DeepSeek assigns the same score to $89\%$ of incidents, leading to the well-known high-agreement-low-$\kappa$ paradox~\cite{feinstein1990high}. On D10, the judge receives no glossary of internal terms. It counts a term as explained when the record defines it or its meaning is recoverable from context, and otherwise relies on its own knowledge of whether the term is widely known, so judges trained on different data may draw that line differently.

\textbf{(3) Finding inconsistencies is a recall-heavy check that the weaker judge performs less thoroughly.} D11 Consistency shows substantive disagreement. Inspection shows that gpt-5 and DeepSeek-R1 are consistent on D11, agreeing within one point on $76\%$ of incidents, while the Grok-4 pairs differ by two points or more on roughly half. For example, on one incident, gpt-5 and DeepSeek-R1 both flag conflicting mitigation times, ``13:30'' in the five-whys against ``15:51'' and ``20:30'' in the structured fields, and score it Very Poor, while Grok-4 reports the prose ``agrees \ldots without contradictions'' and scores it Good. On another, gpt-5 and DeepSeek-R1 both flag that the prose mitigation ``Fixed with TSG'' conflicts with the recorded mitigation field ``auto-mitigated by MR-Adhoc-Fix'' and score it Poor, while Grok-4 reads the two as agreeing and scores it Good. On 1112/3000 incidents, Grok-4 scores D11 at $4$ or above while other judges score $2$ or below.

\observation{\textbf{Finding 9 (RQ6).}
Low $\kappa$ on Clarity partly reflects scores concentrated in a few bands. On D11, Grok-4 overlooks contradictions that gpt-5 and DeepSeek-R1 both catch.}

\subsection{RQ7: How well do PostScore rubric dimensions discriminate from one another?}
\label{sec:pireview-evaluation:within-rubric}

\begin{figure}[t]
\centering
\includegraphics[width=0.84\columnwidth]{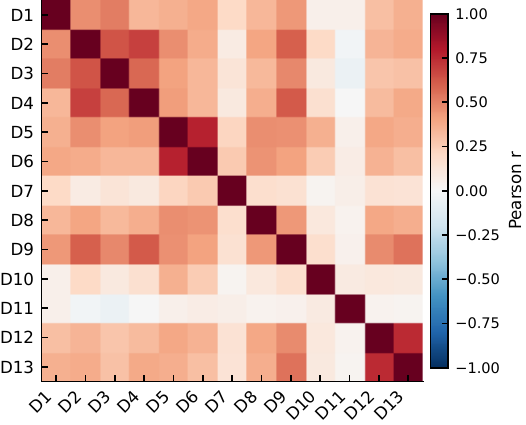}
\vspace{-10pt}
\caption{Pairwise Pearson inter-dimension correlations over 3{,}000 postmortems. Every off-diagonal pair stays below the $\rho = 0.85$ cut.} \label{fig:rq7-corr}
\vspace{-10pt}
\end{figure}

We test whether the thirteen dimensions measure distinct properties or whether some pairs collapse onto a single construct. The question follows Sadler's condition~\cite{sadler2009} (Section~\ref{sec:pireview:rubric}). We perform a pairwise inter-dimension correlation analysis and an exploratory factor analysis (EFA) that checks whether the dimensions collapse onto fewer factors. A pair that both correlates above the cut and shares a latent factor is a failure that calls for rubric revision. Pairs that pass both tests are distinct in the Sadler sense. The results are:

\textbf{(1) Every dimension pair clears the correlation cut.}
We compute the $13 \times 13$ pairwise inter-dimension correlation matrices per LLM family, following practices in~\cite{jiarpakdee2018autospearman, elemam2001confounding}. We treat a pair as a concern only when its correlation exceeds $\rho = 0.85$, the cut recommended by Henseler et~al.~\cite{henseler2015htmt} and adopted for software engineering by Russo and Stol~\cite{russo2021plssem}. While prior studies usually report a single rank coefficient, we report both Pearson and Spearman, so a pair must clear the cut under both before it counts. On the pooled three-judge matrix the largest correlation is $r = 0.77$, between D5 Analysis depth and D6 Root cause specificity, and the Spearman matrix agrees. No pair meets the failure criterion (Figure~\ref{fig:rq7-corr}).

\textbf{(2) EFA recovers the designed pillar structure.}
We run an EFA following established practices~\cite{brookhart2018, ralph2020pandemic, kuutila2026sias, graziotin2022psychometrics}. We first run the Kaiser-Meyer-Olkin (KMO) and Bartlett's tests to confirm that the data suit an EFA, following~\cite{ralph2020pandemic, kuutila2026sias, choudhuri2024genai}. The KMO gauges how much variance the dimensions share and is $0.85$, well above the $0.5$ floor. Bartlett's test of sphericity, which would reject factor analysis if no dimensions correlated, gives $\chi^2 = 16{,}047$ with $p < 0.001$. Both indicate enough shared variance for a meaningful EFA.

We select factors with Horn's parallel analysis~\cite{horn1965rationale} and interpret them under Promax oblique rotation~\cite{hendrickson1964promax, fabrigar1999evaluating}, as recommended in~\cite{graziotin2022psychometrics} and applied in recent SE instruments~\cite{choudhuri2024genai, retzlaff2025measuring}. The analysis retains three factors. \textbf{F1} carries the \textbf{Facts} pillar (D1 Evidence $\lambda{=}0.43$, D2 Impact $0.88$, D3 Detection $0.76$, D4 Timeline $0.81$) with D9 Structure ($0.57$). \textbf{F2} carries the \textbf{Analysis} pillar (D5 $0.78$, D6 $0.90$, D7 $0.26$, D8 $0.31$). \textbf{F3} carries the \textbf{Transfer} pillar (D12 $0.78$, D13 $0.96$). The EFA thus rediscovers three of the four designed pillars. No fourth factor emerges for Clarity as its three dimensions (D9 Structure, D10 Terminology, D11 Consistency) do not move together. This reflects the rubric design, not a defect. Structure, terminology, and consistency are distinct facets of expression that need not co-occur, and a postmortem may be well organized while using unexplained terminology. Keeping the three as separate scores therefore preserves information that a single pooled ``Clarity'' number would discard.

\observation{\textbf{Finding 10 (RQ7).}
PostScore dimensions are discriminant in the Sadler sense. An EFA recovers three factors that match the Facts, Analysis, and Transfer pillars, while Clarity does not form a factor because its dimensions measure distinct facets by design.}

\noindent \textbf{Robustness to %
order and length.} We test two biases known to affect LLMs~\cite{li2024llmsjudges, zheng2023judging}. (1) PostScore is order-invariant, since each dimension is scored independently, and the composite stays at Pearson $r \geq 0.89$ across dimension orderings on all three judges, and (2) it is robust to length with a slope of $+0.087$ per e-fold (i.e., the text gets 2.7$\times$ longer).

\section{A Case Study on Public Postmortems} \label{sec:casestudy}

For generalizability, we collect 300 published postmortems from 60 organizations (including Cloudflare, GitHub, Atlassian, and OpenAI), and score them with PostScore to answer:
\begin{itemize}[leftmargin=*,nolistsep]
\item \textit{RQ8: Does PostScore generalize beyond Microsoft?}
\end{itemize}
We observe that:

\textbf{(1) Two dimensions (D1 Evidence, D10 Terminology) move in predicted directions.} 
D1 Evidence sits on the floor at $1.16$, with $265$ of $300$ postmortems scoring the minimum, because public postmortems are written for users and rarely name an evidence source a reader could retrieve, whereas internal postmortems at Microsoft are written for engineers to improve systems. D10 Terminology reaches $4.10$, the inverse of the internal $2.22$ to $2.52$ band, because a public postmortem is written for outsiders and defines its terms. The two dimensions thus reverse their internal ordering, as the rubric predicts once the audience and citation norm change. Ownership (D12, $1.65$) and Action items (D13, $1.28$) are low, as public posts promise follow-up work but rarely attach an owner, a completion criterion, or a tracked link. The remaining dimensions sit lower than in the internal corpus, since many status-page reports are terser than engineering postmortems.

\observation{\textbf{Finding 11 (RQ8).}
On 300 public postmortems, PostScore shifts with audience and citation norm as the rubric predicts: D1 Evidence floors at $1.16$ while D10 Terminology reaches $4.10$, the inverse of the internal band.}

\textbf{(2) D11 reveals contradictions in public postmortems.} D11 flags $138$ of the $300$ postmortems at the Poor band or below, and we manually inspect PostScore's cited spans to confirm them. For example, a \emph{duration} contradiction appears in a GitHub availability report~\cite{github2026aprilreport}, which heads an incident ``April 01 16:06 UTC (lasting 4 minutes)'' while its body places the impact ``between 15:34 UTC and 16:02 UTC'' and calls it a ``28-minute window''. A \emph{date} contradiction appears in a Bitbucket report~\cite{bitbucket2025incident}, which dates the same incident ``June 13, 2025, between 08:58 UTC and 09:34 UTC'' in its postmortem but ``08:15 and 14:10 UTC on June 14th, 2025'' in its resolution update. A \emph{count} contradiction appears in a writeup of the Wormhole bridge exploit~\cite{wormhole2022rekt}, which states that ``120k whETH'' were minted, then disposes of ``93,750 ETH'' bridged back plus a ``remaining'' tranche of about 36k liquidated. Those parts sum to roughly 130k and exceed the stated mint, so the ``remaining'' amount should be 26,250. A \emph{resolution} contradiction appears in a Wikimedia incident record~\cite{wikimedia2022restapi}, which sets the incident end to ``02:39'' while its own timeline at 02:39 notes that problems ``continue on group0 and group1 wikis''. Those wikis were fixed only at ``11:02'', so the recorded window undercounts the outage by over eight hours. Many of these contradictions are a byproduct of how public postmortems are written. A status-page report accretes across live updates, and a later update may add an account without retracting the earlier one, so conflicting durations, dates, and counts coexist in one record. A human reader may skim the most recent update and move on, but a reader who needs the authoritative version, or an AIOps tool trained on the record, cannot tell which account is true.

\observation{\textbf{Finding 12 (RQ8).}
PostScore flags real, verifiable inconsistencies in public postmortems, showing that it can detect quality issues beyond Microsoft.}

\section{Discussion and Future Work}
\label{sec:discussion}

We describe three takeaways:

\textbf{(1) Quality scoring and downstream tooling must read the whole record.} We show lessons migrate across fields over the decade (Section~\ref{sec:findings:rq1}), and where a field is filled it need not hold sound analysis (Section~\ref{sec:findings:rq2}), so a proxy keyed to a fixed field tracks convention rather than quality.  Hays and White~\cite{hays2024employing} found that documents rot as staff and tooling change and turn ``worse than useless'' once they keep looking authoritative. PostScore reads the whole incident record and scores the substance of the analysis wherever the lesson lives, so the measurement survives the scatter that defeats field-keyed proxies.  We hope PostScore benefits downstream AIOps systems trained on postmortem data~\cite{ahmed2023recommending, saha2022mining, shetty2021softner}.

\textbf{(2) Postmortem quality is a leading indicator of the incident rate.} 
A one-step rise in the PostScore quality at quarter $q$ is associated with a 34\% lower incident rate at $q+1$ (Section~\ref{sec:findings:rq3}). 
A quarter-over-quarter quality drop in a team may flag rising incident risk, so an organization could steer reliability review toward the teams that need it rather than wait for the next outage~\cite{weick2011managing}, and could check whether a process change moved quality before its effect reaches the incident count, much as the quality of other software artifacts signals later defects~\cite{li2023commit, kononenko2015investigating}. The association is predictive rather than causal, so it is best read as a risk signal that prioritizes review attention, not a guarantee of fewer incidents.

\textbf{(3) PostScore can support both retrospective analysis and writing-time feedback.}
PostScore can score a team's history, so a team or researcher can track the trend quarter-by-quarter and read it as a leading indicator of the next quarter's incident rate (Section~\ref{sec:findings:rq3}). For writing-time feedback, PostScore scores a draft and returns, for each dimension, the score, the justification, and the cited span that grounds it. It thus points the author to the weak dimensions and the exact text to fix, such as an inconsistency or an undefined term, before the postmortem is filed. We set no decision thresholds on the composite, so a team should act on the per-dimension scores rather than on a gap such as 2.8 versus 3.7. A low D1, for example, tells the author which evidence to add. Because the Clarity dimensions depend on the judge, an organization should fix one judge model to compare scores over time.

\section{Related Work} \label{sec:related}

Research on postmortems has diagnosed quality problems at small scale. Sillito and Kutomi~\cite{sillito2020failures} analyzed fifteen public postmortems and found that they ``tend to miss details about detection and investigation''. Amusuo et~al.~\cite{amusuo2022reflections} report that of 52 surveyed failure studies, only one used a systematic root cause methodology. Anandayuvaraj et~al.~\cite{anandayuvaraj2026learning} interviewed engineers at five organizations and found failure learning to be ``informal, ad hoc, and inconsistently integrated''. Software process improvement research treats the postmortem as a team learning activity~\cite{birk2002postmortem, dingsoyr2005postmortem}. Game developers publish project postmortems on what went right and wrong~\cite{washburn2016went}. These works study the review activity or project-level lessons, while bug-report quality research asks what makes a report useful to developers~\cite{bettenburg2008makes}. These studies establish that postmortem quality is uneven, but none supplies an instrument that scores the written record of an incident. We close that gap with PostScore, which scores postmortem quality for a researcher studying the record or a team auditing its own.

Lou et~al.~\cite{lou2013software} report software analytics for incident management of online services, and Chen et~al.~\cite{chen2020brain} report a two-year empirical study of incident management. %
Somani et~al.~\cite{somani2025drp} evaluate the DrP platform at Meta over five years with a quasi-experimental design. A growing body of LLM tooling reads the incident record to recommend root causes and mitigations, such as RCACopilot~\cite{chen2024rcacopilot} and RCAgent~\cite{wang2024rcagent}, while cross-lifecycle methods augment diagnosis with data from prior incidents~\cite{goel2024xlifecycle}, a direction recent AIOps surveys chart for the LLM era~\cite{zhang2025survey}. AIOpsLab~\cite{chen2025aiopslab} treats the postmortem as an artifact that agents both produce and read back, which makes its quality a precondition for such tooling.

Reporting guidelines such as PRISMA, CONSORT, and CARE record each checklist item as present or absent and are applied by trained human readers~\cite{prisma2020, consort2010, gagnier2013care}. PostScore instead grades each dimension on an anchored 5-point scale with an LLM judge, so one rubric can run over a decade of postmortems. Formalizing PostScore into a reporting guideline through a consensus process~\cite{moher2010} is future work.

\section{Threats to Validity} \label{sec:threats}

For construct validity, PostScore is an LLM-judged measurement, so its scores could be specific to one LLM family.
We test its robustness across three families. The composite is stable ($r \geq 0.85$) and 7 of 13 dimensions reach good agreement (Section~\ref{sec:pireview-evaluation:kappa}).
Human raters have not yet applied the rubric, and RQ5 checks only the evidence PostScore cites on 6 of 13 dimensions, so agreement with expert 1--5 judgments remains untested. 
For internal validity, a decade of schema drift (e.g., renamed columns, deprecated tables, and lesson content that migrates across fields) is the dominant threat to the empirical study.
We mitigate it by restricting the analysis to fields that persist across the ten-year window and by scoring the whole incident record rather than any single field (Section~\ref{sec:findings:rq1}).
For external validity, we base our study on the corpus of Microsoft, so its conventions, severity definitions, and authoring norms may not transfer.
Our case study mitigates this by applying PostScore to 300 public postmortems (Section~\ref{sec:casestudy}), where the scores move in the directions the rubric predicts and flag verifiable contradictions.
For conclusion validity, the RQ3 panel rests on ten teams over 36 quarters, %
so they may differ from the wider population of teams. 
Unknown time-varying confounders may remain, so we read the association as predictive rather than causal.

\section{Conclusion} \label{sec:conclusion}

Postmortems are how teams learn from incidents, yet no instrument has measured their quality. We proposed PostScore, an LLM-judged framework that scores an incident postmortem on thirteen anchored dimensions under the FACT pillars, with a three-valued sufficiency gate. PostScore cites evidence consistent with a human-curated dataset, and its composite is stable across three LLM families. Within a team, a one-step rise in the composite at quarter $q$ is associated with a 34\% lower incident rate at $q+1$. On 300 public postmortems from 60 organizations, PostScore shifts with audience as the rubric predicts and flags verifiable contradictions. Future work includes %
evaluating writing-time feedback and replicating the incident-rate association across other organizations.

\balance

\bibliographystyle{IEEEtran}

\end{document}